\documentclass[manuscript,nonacm,screen]{acmart}
\usepackage{amsmath,multirow,array,adjustbox}
\usepackage{tikz}
\usetikzlibrary{arrows.meta,calc,positioning}
\graphicspath{{figures/}}

\newcommand{\R}{\mathbb{R}}
\usepackage{float}
\title[STAR-EEG: Sparse-to-Dense EEG Reconstruction]{STAR-EEG: Sparse-to-Dense Topology-Aware Residual Learning for EEG Reconstruction}
\author{Hongyu Lin}
\affiliation{\institution{Institute of Artificial Intelligence, Xiamen University}\city{Xiamen}\country{China}}
\email{hylin@stu.xmu.edu.cn}
\author{Juncong Lin}
\authornote{Corresponding author.}
\affiliation{\institution{School of Informatics, Xiamen University}\city{Xiamen}\country{China}}
\email{jclin@xmu.edu.cn}

\begin{document}
\begin{abstract}
Sparse electroencephalography (EEG) montages reduce acquisition burden in affective analysis of responses to multimedia content, but make dense scalp-signal reconstruction underdetermined. We present Sparse-to-Dense Topology-Aware Residual Learning for EEG (STAR-EEG), a topology-guided prior--residual framework that combines an explicit coarse estimate with graph-temporal residual refinement while preserving observed channels exactly. The coarse estimate exploits electrode geometry at moderate sparsity and training-derived channel statistics at higher missing rates, allowing the nonlinear network to focus on residual structure across multiple spatial ranges and temporal scales. Evaluation on SEED-IV includes a five-seed fixed-partition benchmark and five subject-disjoint folds covering 15 participants. When reconstructing 62 channels from eight observed electrodes, STAR-EEG achieves a mean full-montage normalized mean-square error of 0.2542, compared with 0.4461 for graph-Laplacian interpolation. Under subject-disjoint evaluation, residual refinement reduces missing-channel error relative to the matched ridge prior for all 15 subjects at fourfold upsampling and 14 of 15 at eightfold upsampling. Spectral, scalp-topographic, and frozen-decoder analyses further assess information retention, while batch-one inference requires 4.91--7.81 ms on an RTX 4090. Together, these results support explicit coarse priors with topology-aware residual refinement as an effective and computationally efficient framework for fixed-montage EEG reconstruction with evaluation of emotion-information retention.
\end{abstract}
\maketitle
\section{Introduction}
Electroencephalography (EEG) provides noninvasive, millisecond-scale measurements of brain activity and underpins applications ranging from neural monitoring to brain--computer interfaces. Its spatial sampling, however, is tied directly to the number and placement of scalp electrodes. High-density systems capture the scalp field more finely, but the additional electrodes, amplifier channels, and preparation requirements increase equipment cost and setup time and make acquisition less portable. These constraints motivate sparse, wearable, and mobile EEG systems, particularly for affective analysis of responses to multimedia content, where recording increasingly takes place outside the laboratory. Reducing the montage makes acquisition more practical, but it also leaves large portions of the scalp field unobserved and can limit subsequent spatial, spectral, topographic, and decoding analyses. Sparse-to-dense reconstruction therefore estimates signals at unmeasured scalp locations while retaining every value that was physically acquired~\cite{kwon2019eegsr,svantesson2021virtual}.

The target application determines what counts as successful reconstruction. A waveform-level fit is necessary but not sufficient: downstream analyses rely on the spatial and spectral organization of the scalp field and on the affective information carried within it, so a result that matches signals pointwise yet distorts oscillatory content, scalp-potential patterns, or emotion-related structure is of limited practical value even when its average error is low. Reconstruction quality should therefore be assessed at several levels---waveform fidelity, scalp-field organization, and task-relevant information retained by a fixed decoder. A trustworthy dense estimate also defines a common, standardized representation across devices: it enables montage harmonization, cross-density analysis, and the reuse of pipelines developed for dense systems when low-density or wearable recordings must be analyzed alongside conventional layouts.

Recovering the scalp field from sparse observations is difficult for three structural reasons. First, removing an electrode eliminates an entire time series rather than an isolated value, so the missing data are organized jointly in space and time. Second, the remaining electrodes lie on an irregular curved surface, which image-grid interpolation does not directly respect. Third, spatially adjacent electrodes need not exhibit identical dynamics, whereas long-range and frequency-dependent relations between functionally linked regions also carry information. Existing methods address parts of this problem. Classical interpolation is transparent and requires no training corpus: spherical splines model the scalp as a smooth spherical surface~\cite{perrin1989spherical}, and graph-signal methods formalize smoothness and sampling on irregular domains~\cite{pesenson2008sampling,shuman2013graph,anis2016sampling}; both expose what can be recovered from geometry alone, but neither captures dataset-dependent cross-channel dynamics. Learned approaches use convolutional networks, transformers, state-space models, and diffusion to capture richer relations~\cite{corley2025deepsr,kwon2019eegsr,svantesson2021virtual,tang2023deepeegsr,zhang2024maser,li2025estformer,wang2024stad}, and recent variants further incorporate electrode positions, spatial priors, or topology~\cite{srgdiff2026,lomoio2026dibima,yao2026topodiff,kang2026tgsd}. They nevertheless leave two issues unresolved. When a flexible model is asked to infer both the predictable coarse field and its fine deviations, the contribution of the learned component cannot be separated from what geometry and training-set statistics already provide, so the source of any gain remains untestable. In addition, reconstruction is often allowed to overwrite measured channels, even though the physically acquired samples are the only values known exactly.

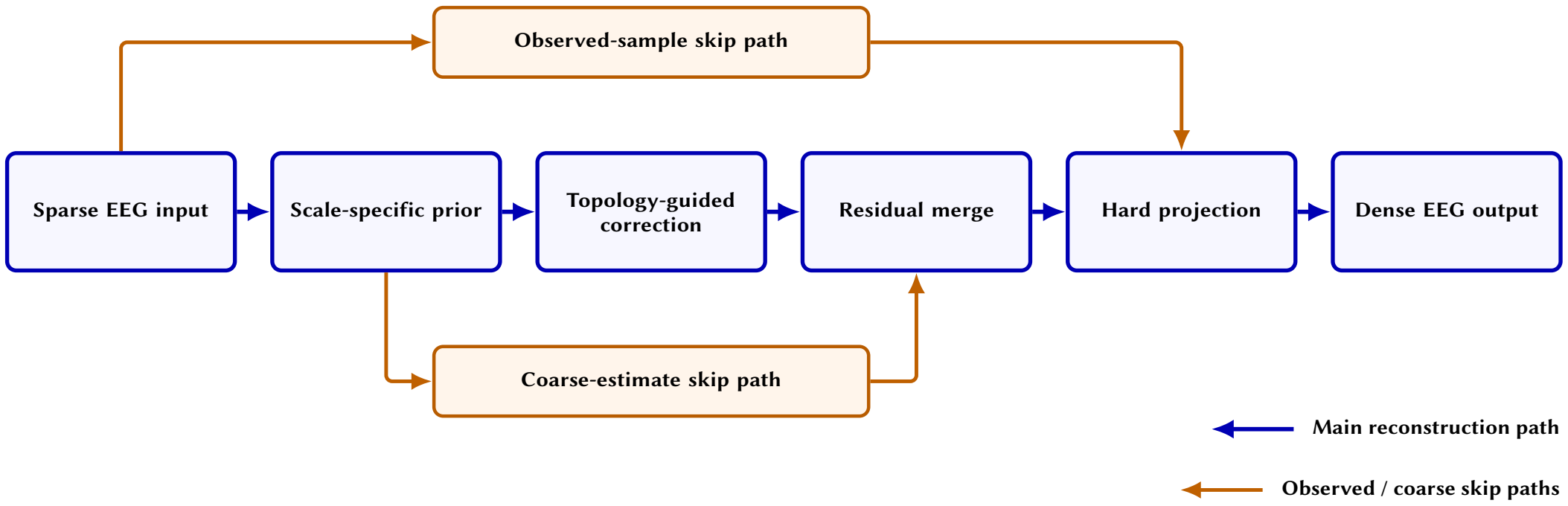
\begin{figure}[!t]
\centering
\resizebox{0.92\textwidth}{!}{
\begin{tikzpicture}[
  font=\sffamily\footnotesize\bfseries,
  mainblock/.style={
    draw=blue!70!black,fill=blue!3,rounded corners=3pt,align=center,
    text width=2.35cm,minimum width=2.62cm,minimum height=1.35cm,
    inner xsep=3pt,inner ysep=4pt,line width=1.3pt
  },
  branch/.style={
    draw=orange!72!black,fill=orange!8,rounded corners=3pt,align=center,
    text width=4.72cm,minimum width=5.00cm,minimum height=0.80cm,
    inner xsep=3pt,inner ysep=3pt,line width=1.1pt
  },
  flow/.style={-{Latex[length=2.6mm,width=2.2mm]},line width=1.4pt,
    draw=blue!70!black},
  skip/.style={-{Latex[length=2.4mm,width=2.0mm]},line width=1.2pt,
    draw=orange!75!black,rounded corners=2pt},
  legend/.style={font=\sffamily\footnotesize\bfseries,text=black,
    inner sep=0pt,anchor=east}
]

\node[mainblock] at (0,0)     (input)    {Sparse EEG input};
\node[mainblock] at (3.05,0)  (prior)    {Scale-specific prior};
\node[mainblock] at (6.10,0)  (residual) {Topology-guided correction};
\node[mainblock] at (9.15,0)  (merge)    {Residual merge};
\node[mainblock] at (12.20,0) (project)  {Hard projection};
\node[mainblock] at (15.25,0) (output)   {Dense EEG output};

\draw[flow] (input.east)    -- (prior.west);
\draw[flow] (prior.east)    -- (residual.west);
\draw[flow] (residual.east) -- (merge.west);
\draw[flow] (merge.east)    -- (project.west);
\draw[flow] (project.east)  -- (output.west);

\node[branch] at (6.10,1.95) (observed) {Observed-sample skip path};
\node[branch] at (6.10,-1.95)(coarse)  {Coarse-estimate skip path};

\draw[skip] (input.north)   |- (observed.west);
\draw[skip] (observed.east) -| (project.north);
\draw[skip] (prior.south)   |- (coarse.west);
\draw[skip] (coarse.east)   -| (merge.south);

\node[legend] at (16.56,-2.50) (leg1) {Main reconstruction path};
\draw[flow] ([xshift=-6pt]leg1.west) -- ++(-0.95,0);
\node[legend] at (16.56,-3.20) (leg2) {Observed / coarse skip paths};
\draw[skip] ([xshift=-6pt]leg2.west) -- ++(-0.95,0);

\end{tikzpicture}}
\caption{STAR-EEG reconstructs dense EEG through a coarse-to-residual path: a scale-specific coarse estimate and a topology-guided correction are merged, after which a hard projection copies every observed channel exactly.}
\Description{A left-to-right computation graph. Sparse measured EEG enters an explicit coarse estimator, then a graph-temporal residual network. The two outputs are combined and projected so observed rows are copied exactly. Geometry supplies the moderate-sparsity prior; training-only channel statistics supply the higher-sparsity priors.}
\label{fig:pipeline}
\end{figure}

Our central hypothesis is that these two kinds of information are better supplied by separate, complementary components. A fixed coarse estimator predicts the field that can be recovered without nonlinear learning---geometry-based interpolation at moderate sparsity and a channel map fitted on training data at higher sparsity---while a learned correction addresses the residual structure. Because the coarse estimator is fixed and shared across variants, the incremental value of nonlinear refinement is directly testable by comparing the complete model with the identical estimator alone, most rigorously on subjects excluded from all model fitting. We instantiate this hypothesis in Sparse-to-Dense Topology-Aware Residual Learning for EEG (STAR-EEG; Fig.~\ref{fig:pipeline}): a scale-specific coarse estimate and a mask- and scale-conditioned graph-temporal residual are merged, and a final hard projection restores every observed channel exactly. Inference requires one deterministic forward pass.

This work makes three contributions. First, STAR-EEG introduces an explicit prior--residual formulation that integrates scale-specific coarse estimation, topology-guided correction, and exact observation consistency. Second, a matched subject-disjoint design isolates the incremental contribution of nonlinear refinement over the identical fitted prior, while multi-seed ablations quantify the roles of the statistical prior, temporal pyramid, and multi-hop propagation. Third, a multi-level evaluation links waveform reconstruction to spectral, scalp-topographic, and frozen-decoder retention, complemented by a channel-level stress analysis of extreme observed-channel events.

\section{Related Work}
\subsection{Coordinate and Graph-Based EEG Interpolation}
Spherical-spline interpolation estimates scalp potentials as a smooth function on a spherical surface~\cite{perrin1989spherical}. It requires electrode coordinates rather than a training corpus and provides a reference for channel repair and montage conversion. Graph signal processing extends smoothness and sampling concepts to irregular domains~\cite{pesenson2008sampling,shuman2013graph,anis2016sampling}. A graph-harmonic extension estimates missing values by minimizing Laplacian energy subject to the observed values. Both approaches expose what can be recovered from geometry and a smoothness assumption alone.

Sparse observations leave spatial detail underdetermined, and a fixed geometric prior does not capture all cross-channel dynamics. STAR-EEG retains an explicit coarse estimate but learns a correction to it. At higher missing rates, the coarse estimate itself uses training-derived statistics. The resulting formulation separates geometric assumptions, fitted channel relations, and nonlinear refinement rather than assigning the complete reconstruction to a single interpolator.

\subsection{Learned EEG Spatial Super-Resolution}
Corley and Huang explored adversarial learning for EEG upsampling~\cite{corley2025deepsr}, and Kwon \emph{et al.} evaluated convolutional spatial super-resolution~\cite{kwon2019eegsr}. Svantesson \emph{et al.} studied convolutional virtual electrodes on clinical EEG, including comparisons with spherical splines and expert assessment~\cite{svantesson2021virtual}. These studies motivate learning channel relations from data while evaluating the reconstructed waveforms beyond their numerical error.

Subsequent methods incorporate additional spatial and temporal structure. Deep-EEGSR relates structural and functional connectivity~\cite{tang2023deepeegsr}; ESTformer models spatiotemporal dependencies through attention~\cite{li2025estformer}; and MASER uses state-space modeling for spatial super-resolution~\cite{zhang2024maser}. Attention and graph networks provide general mechanisms for temporal interaction and topology-aware propagation~\cite{vaswani2017attention,kipf2017gcn,velickovic2018gat}. STAR-EEG couples node-conditioned multi-range graph propagation and temporal refinement to an explicit coarse estimate. This decomposition turns nonlinear refinement into a directly testable component through comparison with the matched prior, while hard projection guarantees exact observation consistency.

\subsection{Diffusion and Topology-Aware Generation}
Diffusion models learn a conditional reconstruction process through denoising~\cite{ho2020ddpm}. STAD applies spatiotemporal adaptive diffusion to EEG super-resolution~\cite{wang2024stad}. SRGDiff introduces step-aware residual guidance for EEG reconstruction~\cite{srgdiff2026}; because its preprocessing, data partitions, and model-selection protocol differ from ours, we treat its published results as literature context rather than as a controlled quantitative comparator. Topology-aware diffusion also uses structured conditioning: the TopoDiff preprint combines topographic representations with channel-relation graphs~\cite{yao2026topodiff}, while the TGSD preprint combines hierarchical spatial priors with temporal and channel-wise state-space modeling~\cite{kang2026tgsd}.

STAR-EEG targets deterministic, latency-sensitive reconstruction through a single application of the coarse map and learned residual. This formulation provides repeatable outputs for a fixed checkpoint and enables direct measurement of the reconstruction accuracy--cost trade-off.

\subsection{Evaluation Beyond Pointwise Error}
Waveform error, spectral content, and downstream utility describe different aspects of a reconstruction. SEED and SEED-IV support affective EEG analysis~\cite{zheng2015seed,zheng2018seediv}, making fixed-decoder comparisons useful for assessing how much task information remains accessible. Pretrained EEG models such as BENDR, LaBraM, EEGPT, and NeuroLM likewise emphasize representation quality~\cite{bendr2021,labram2024,eegpt2024,neurolm2024}, although their principal task differs from recovering missing acquisition channels.

STAR-EEG is evaluated using waveform metrics, spectral and topographic summaries, and classifiers trained only on dense EEG and then frozen. Freezing the decoder separates information retention from decoder adaptation to reconstruction artifacts. Together, the frozen-decoder, waveform, spectral, and topographic evaluations characterize complementary forms of information retained by the reconstructed signals.

Accordingly, the central contribution of STAR-EEG is a testable prior--residual decomposition: the matched coarse estimator defines the predictable linear component, and the graph-temporal network is evaluated by the additional structure it recovers. This design connects architectural choices to an explicit empirical question rather than treating the complete network as an indivisible predictor.

\section{Problem Formulation and STAR-EEG}
\subsection{Sparse-to-Dense Reconstruction}
We consider reconstruction of complete EEG windows from a fixed subset of observed electrodes, with the acquired channels preserved exactly. Let $\mathbf{X}\in\R^{C\times T}$ denote a dense EEG window with $C$ channels and $T$ time samples. A binary mask $\mathbf{m}\in\{0,1\}^{C}$ indicates observed electrodes, and $\mathbf{M}=\mathbf{m}\mathbf{1}_{T}^{\top}$ broadcasts the mask over time. The sparse observation is
\begin{equation}
    \mathbf{Y}=\mathbf{M}\odot\mathbf{X}.
\end{equation}
Here $\odot$ denotes elementwise multiplication and $\mathbf{1}_{T}$ is the all-ones vector. For an upsampling factor $s\in\{2,4,8\}$, the model estimates $\widehat{\mathbf{X}}=f_{\theta}(\mathbf{Y},\mathbf{m},s)$. The output satisfies hard observation consistency,
\begin{equation}
 \widehat{\mathbf{X}}=\mathbf{M}\odot\mathbf{Y}+(\mathbf{1}-\mathbf{M})\odot\widehat{\mathbf{X}}_{\mathrm{miss}},
 \label{eq:consistency}
\end{equation}
so the algorithm never changes a measured channel. This constraint narrows the learning problem to the missing rows of the signal matrix. With the coarse prior fixed after fitting on the training subset, the scale-specific parameters are learned as
\begin{equation}
 \theta_s^*=\arg\min_{\theta_s}\frac{1}{|\mathcal D_{\rm fit}|}
 \sum_{\mathbf X\in\mathcal D_{\rm fit}}
 \mathcal L_s\big(f_{\theta_s}(\mathbf M_s\odot\mathbf X,\mathbf m_s,s),\mathbf X\big),
 \label{eq:taskobjective}
\end{equation}
where $\mathcal D_{\rm fit}$ is the training subset, $\mathbf m_s$ is the fixed observation mask, and $\mathcal L_s$ is the masked loss defined below. A separate model is trained for each scale and its fixed mask.

Fixed farthest-point masks over the 62-channel SEED-IV montage retain 31, 16, and 8 electrodes in the nominal $2\times$, $4\times$, and $8\times$ settings, respectively. The experiments evaluate these three specified observation layouts.

\subsection{Electrode Graph}
Each electrode has a coordinate $\mathbf{p}_{i}\in\R^{3}$. A symmetric $k$-nearest-neighbor graph connects spatial neighbors using Gaussian weights,
\begin{equation}
 A_{ij}=\exp\!\left(-\frac{\|\mathbf{p}_{i}-\mathbf{p}_{j}\|_{2}^{2}}{2\sigma^{2}}\right)
 \mathbb{I}\left[j\in\mathcal{N}_{k}(i)\;\vee\;i\in\mathcal{N}_{k}(j)\right].
\end{equation}
Let $\mathbf{D}$ be the degree matrix and $\mathbf{L}=\mathbf{I}-\mathbf{D}^{-1/2}\mathbf{A}\mathbf{D}^{-1/2}$ the normalized Laplacian. The graph supplies a harmonic interpolation operator and eight nontrivial low-frequency Laplacian eigenvectors for positional encoding. For message passing, a separate operator adds self-loops and normalizes each row. The graph uses $k=6$, with $\sigma$ set to the median nonzero pairwise electrode distance.

For the harmonic prior, partition the Laplacian into observed ($o$) and missing ($u$) nodes. The regularized minimum-energy extension is
\begin{equation}
 \widetilde{\mathbf{X}}_{u}=-(\mathbf{L}_{uu}+\epsilon\mathbf{I})^{-1}\mathbf{L}_{uo}\mathbf{X}_{o},
 \label{eq:harmonic}
\end{equation}
with observed rows copied unchanged. The regularizer $\epsilon=10^{-3}$ stabilizes the solution; the implementation evaluates the regularized block using a pseudoinverse. Equation~\eqref{eq:harmonic} is used as the $2\times$ coarse prior in the reported configuration, where the observation graph remains sufficiently dense.

\subsection{Training-Only Statistical Prior}
At higher missing rates, many unobserved electrodes are separated from the retained set by several graph steps. STAR-EEG therefore fits a linear channel map using training windows only. Let $\mathbf{Z}_{o}\in\R^{N\times C_{o}}$ contain standardized observed-channel samples pooled across training windows and sampled time points, and let $\mathbf{Z}\in\R^{N\times C}$ contain the corresponding dense samples. The ridge solution is
\begin{equation}
 \mathbf{W}_{s}=\arg\min_{\mathbf{W}}\|\mathbf{Z}_{o}\mathbf{W}^{\top}-\mathbf{Z}\|_{F}^{2}
 +\lambda_{s}\|\mathbf{W}\|_{F}^{2}.
 \label{eq:ridge}
\end{equation}
The map has $\mathbf W_s\in\R^{C\times C_o}$. Its observed-output rows are replaced by the identity map from observed inputs, so measured channels remain exact. The implementation scales the ridge coefficient by the average diagonal energy of $\mathbf{Z}_{o}^{\top}\mathbf{Z}_{o}$, which makes the numerical regularization less sensitive to sample count and amplitude scale. No validation or test sample contributes to $\mathbf{W}_{s}$.

The statistical map captures training-set cross-channel covariance and supplies a global linear estimate for residual refinement. It is fitted separately for each training partition and observation mask, including every subject-disjoint fold.

\subsection{Topology-Guided Residual Network}
STAR-EEG writes the missing-channel estimate as
\begin{equation}
 \widehat{\mathbf{X}}_{\mathrm{miss}}=\widetilde{\mathbf{X}}_{s}+\gamma_{s}\Delta_{\theta}(\mathbf{Y},\mathbf{m},s),
 \label{eq:residual}
\end{equation}
where $\widetilde{\mathbf{X}}_{s}$ is the selected coarse prior and $\gamma_{s}$ is a learned residual scale. Node features concatenate the observation mask, a scale embedding, graph spectral coordinates, regional electrode embeddings, and bandpower summaries computed from the observed signal. These features condition how information propagates over the electrode graph.

For message passing, let $\mathbf{P}=\widetilde{\mathbf{D}}^{-1}(\mathbf{A}+\mathbf{I})$, where $\widetilde{\mathbf{D}}$ contains the row sums of $\mathbf{A}+\mathbf{I}$. The spatial block uses $\mathbf{P}^{r}$ for $r=1,\ldots,R$, with $R=3$. Suppressing the hidden-feature dimension for clarity, propagation on a channel-by-time slice $\mathbf{H}\in\R^{C\times T}$ is written as
\begin{align}
 \mathbf{G}^{(r)} &= \mathbf{P}^{r}\mathbf{H},\\
 \alpha_{ir} &= \operatorname{softmax}_{r}(g(\mathbf{q}_{i}))_{r},\\
 \mathbf{U}_{i,:} &= \sum_{r=1}^{R}\alpha_{ir}\mathbf{G}^{(r)}_{i,:},\\
 \mathbf{H}' &= \operatorname{GN}\!\left(\mathbf{H}+\operatorname{Dropout}(\mathcal{T}(\mathbf{U}))\right).
 \label{eq:multihop}
\end{align}
Here $g$ is a two-layer network, $\mathbf{q}_{i}$ includes the scale-conditioned node features, $\mathcal{T}$ is a temporal convolutional transformation, and $\operatorname{GN}$ denotes group normalization. Each electrode mixes the same precomputed propagation ranges with its own weights. Self-loops retain local information within every range, and the single-hop variant retains only $\mathbf{P}$.

\subsection{Temporal Refinement and Training Objective}
The higher-sparsity configurations use a temporal pyramid with parallel channel-mixing one-dimensional convolutions at dilation rates $1,2,4,8,16,32$. Each layer concatenates the branch outputs, applies pointwise mixing, and adds a scale-gated residual followed by group normalization. Three such layers are specified in the $4\times$ and $8\times$ templates. The $2\times$ harmonic configuration uses the graph blocks and coarse/fine prediction head without this pyramid. These are scale-specific models, rather than one checkpoint jointly trained at all scales.

The prediction head combines a full-resolution temporal branch with a pooled and linearly upsampled branch using scale-dependent weights. The higher-sparsity configurations also include a small gated detail branch operating on the difference between the hidden signal and its local temporal average. These transformations predict the correction in Eq.~\eqref{eq:residual}; the final observation-consistency projection applies regardless of the head configuration.

Training uses standardized signals. For one window, the implemented reconstruction term is
\begin{equation}
 \mathcal{L}_{\mathrm{rec}}=\frac{1}{CT}\sum_{c,t}(1-M_{ct})\,
 \ell_{\mathrm{smooth\text{-}L1}}(\widehat{X}_{ct},X_{ct}).
\end{equation}
The loss is averaged over all channel--time positions, including zero contributions from observed positions; the observed-channel term in the implementation is zero under hard consistency. This differs from normalizing by the number of missing positions. The higher-sparsity recipes additionally use a missing-channel NMSE term,
\begin{equation}
 \mathcal{L}=\mathcal{L}_{\mathrm{rec}}+\beta_s
 \frac{\sum_{c,t}(1-M_{ct})(\widehat{X}_{ct}-X_{ct})^2}
 {\max\!\left(\sum_{c,t}(1-M_{ct})X_{ct}^{2},10^{-8}\right)}.
\end{equation}
The batch loss averages these window losses. The $4\times$ and $8\times$ weights are $\beta_s=0.02$ and $0.025$, respectively; the $2\times$ configuration has no NMSE auxiliary. The evaluated configuration applies this term throughout training. Scale-specific training budgets and hyperparameters are provided in the supplement.

\subsection{Computational Characteristics}
Inference applies the coarse map, graph-temporal correction, and consistency projection once. For a fixed checkpoint in evaluation mode, the output is deterministic. With hidden width fixed, the dense propagation implementation costs $O(RC^{2}T)$ per block. Temporal convolution cost is linear in window length for fixed channel counts, hidden widths, and kernels. Section~\ref{sec:efficiency} reports measured costs for the complete architecture.

\section{Materials and Evaluation Protocol}
\subsection{Data and Reconstruction Scales}
SEED-IV is the primary benchmark, providing a 62-electrode montage and recordings from four emotion categories across three sessions~\cite{zheng2018seediv}. We use 4-s windows containing 800 samples at 200 Hz. Two protocols separate optimization variability within a fixed partition from reconstruction in held-out subjects.

The within-partition benchmark uses disjoint sets of 28,012 training, 2,048 validation, and 7,515 test windows. Windows from the same subject, session, or trial can occur in different partitions. STAR-EEG and the local baselines share the fixed masks and test tensors; this protocol evaluates reconstruction within the sampled population.

The subject-disjoint evaluation uses five folds at $4\times$ and $8\times$. Each fold assigns 10 subjects to training, two to validation, and three to testing, so all 15 participants are held out once. Normalization, ridge fitting, neural training, and checkpoint selection use only the corresponding training or validation subjects. Each scale--fold run uses optimization seed 67. Trials are divided into start-aligned, non-overlapping 800-sample windows, with trailing samples discarded.

SEED provides a separate-corpus evaluation with independently fitted normalization, channel priors, and neural parameters~\cite{zheng2015seed}. Its training pool contains 29,610 windows, including 2,048 reserved for validation, and its test set contains 8,280 windows. The supplement reports the corpus-specific results.

\subsection{Training and Model Selection}
Normalization statistics and the ridge prior are estimated from train-fit windows, and neural parameters are optimized on the same subset. Checkpoints are selected on the train-derived validation subset; the held-out test subset is used only for final evaluation. The selection rule minimizes validation NMSE at $2\times$ and $8\times$ and uses a validation PCC objective with an NMSE penalty at $4\times$. The complete selection objective and scale-specific settings are provided in the supplement.

\subsection{Baselines and Comparison Categories}
The within-partition benchmark includes zero filling, channel mean, nearest-neighbor, linear, cubic, spherical-spline, and graph-Laplacian interpolation, together with UNet1D, GAT, and GraphSAGE neural controls. Figure~\ref{fig:baseline-nmse} displays representative baselines; the supplement reports the full NMSE comparison and neural seed variability. The subject-disjoint experiment compares STAR-EEG with its identical fitted ridge prior, graph-Laplacian interpolation, and spherical splines. Neural-baseline comparisons are confined to the within-partition protocol.

\subsection{Metrics}
NMSE compares squared reconstruction error with target energy; PCC measures correlation between aligned reconstructed and target signals; and SNR expresses a signal-to-error ratio in decibels. For a target $\mathbf x_n$ and prediction $\hat{\mathbf x}_n$ flattened over the evaluated channels and time points, the definitions for nondegenerate windows are
\begin{align}
 e_n&=\|\hat{\mathbf x}_n-\mathbf x_n\|_2^2,\qquad
 q_n=\|\mathbf x_n\|_2^2,\\
 \mathrm{NMSE}&=\frac{1}{N}\sum_n\frac{e_n}{q_n},\\
 \mathrm{PCC}&=\frac{1}{N}\sum_n
 \frac{\langle\hat{\mathbf x}_n^c,\mathbf x_n^c\rangle}
 {\|\hat{\mathbf x}_n^c\|_2\|\mathbf x_n^c\|_2},\\
 \mathrm{SNR}&=\frac{1}{N}\sum_n10\log_{10}(q_n/e_n),
\end{align}
where superscript $c$ denotes centering within a flattened window and $N$ is the number of test windows. Mean SNR is not obtained by converting the mean NMSE because the logarithm is applied before averaging.

The within-partition benchmark evaluates the full montage, including exactly preserved observed channels. The primary subject-disjoint endpoint evaluates missing channels only: window-level NMSE is averaged within each held-out subject and then equally across the 15 subjects. These two endpoints have different channel and averaging scopes. Accordingly, the numerical scale of the subject-disjoint NMSE in Table~\ref{tab:subject-disjoint} should not be compared directly with the full-montage NMSE in Fig.~\ref{fig:baseline-nmse}. Subject-level and pooled ratios of summed error to target energy provide sensitivity analyses. Paired differences use held-out subjects as the analysis unit; hierarchical confidence intervals resample folds and then the three test subjects within each sampled fold. Subject-level Wilcoxon signed-rank tests use Holm adjustment over the four scale-by-baseline NMSE comparisons. The hierarchical intervals describe mean effects, whereas the signed-rank tests assess the paired difference distribution. Paired effects are computed from unrounded subject-level values and may therefore differ slightly from differences between rounded marginal means in the tables.

Within-partition feature evaluation uses five bands: delta (1--4 Hz), theta (4--8 Hz), alpha (8--13 Hz), beta (13--30 Hz), and gamma (30--75 Hz). We compute $\log(1+\text{bandpower})$, evaluate error and correlation per band, and average the five scores. Topomap RMSE compares per-electrode log-bandpower averaged over test windows, then averages RMSE over bands. Graph-smoothness error is the mean absolute discrepancy between window-level Laplacian energies normalized by $CT$.

Secondary subject-disjoint analyses evaluate missing-channel spectral and topographic fidelity using a gamma range of 30--45 Hz and window-level topographic correlation. Subject-paired bootstrap intervals use 100,000 replicates. These are unadjusted 95\% intervals; Holm correction is applied separately to the eight scale-by-metric-by-baseline Wilcoxon tests. Detailed definitions and results are provided in the supplement.

EEGNet~\cite{lawhern2018eegnet} and ShallowConvNet~\cite{schirrmeister2017deep} provide task-level checks. Each decoder is trained on dense training EEG, selected using a training-derived validation subset, and frozen before evaluation on dense or reconstructed test signals. STAR-EEG values average five reconstruction seeds with the decoder held fixed. This protocol assesses information accessible to the same decoder without adapting it to method-specific reconstruction artifacts.

\subsection{Reporting and Statistical Scope}
Within-partition STAR-EEG results report mean $\pm$ sample standard deviation over seeds 67--71; ablations and local neural baselines use seeds 67--69. Deterministic baselines yield one value per setting. The subject-disjoint experiment reports 15 held-out-subject outcomes from five folds, with one optimization seed per fold. Seed standard deviations quantify optimization variability, while subject-level intervals quantify variation in the held-out evaluation. 

\section{Results}
\subsection{Strict Subject-Disjoint Evaluation}
Nonlinear refinement improves the matched ridge prior at both evaluated scales (Table~\ref{tab:subject-disjoint}). At $4\times$, the reduction in subject-macro mean-window NMSE is 0.0912, with all 15 subjects and all five fold means favoring STAR-EEG (hierarchical 95\% CI $[0.0674,0.1214]$; Holm $p=0.000244$). At $8\times$, NMSE is 0.6884 for STAR-EEG and 0.7834 for ridge-only; 14/15 subjects and all five fold means favor refinement (hierarchical 95\% CI for the reduction $[0.0702,0.1245]$; Holm $p=0.000366$).

The comparison with Graph Laplacian is scale dependent. At $8\times$, STAR-EEG achieves lower subject-macro mean-window NMSE (0.6884 versus 0.8916), with 14 of 15 subject differences and all five fold means favoring STAR-EEG (Holm-adjusted Wilcoxon $p=0.013428$). The hierarchical confidence interval for the mean reduction spans zero ($[-0.0285,0.5913]$), indicating uncertainty in the magnitude of the mean effect despite the consistent subject- and fold-level direction. At $4\times$, Graph Laplacian retains lower aggregate NMSE, whereas STAR-EEG achieves higher PCC, SNR, and topographic correlation. The two methods therefore exhibit different advantages in amplitude-error and structure-retention metrics.

\begin{table}[t]
\centering
\caption{Strict subject-disjoint missing-channel reconstruction. Values are subject-macro means over 15 held-out subjects. Lower NMSE and higher PCC/SNR are better. Paired effects are computed from unrounded subject-level values and can differ slightly from differences between the rounded marginal means shown here.}
\label{tab:subject-disjoint}
\small
\setlength{\tabcolsep}{3.5pt}
\begin{adjustbox}{max width=\linewidth}
\begin{tabular}{llrrr}
\toprule
Scale & Method & NMSE & PCC & SNR (dB) \\
\midrule
$4\times$ & STAR-EEG & 3.4325 & \textbf{0.7606} & \textbf{4.8526} \\
 & Ridge-only & 3.5238 & 0.7102 & 3.8818 \\
 & Graph Laplacian & \textbf{1.4335} & 0.7170 & 3.9655 \\
 & Spherical spline & 4.5630 & 0.7248 & 3.8094 \\
\midrule
$8\times$ & STAR-EEG & \textbf{0.6884} & \textbf{0.7257} & \textbf{4.2136} \\
 & Ridge-only & 0.7834 & 0.6680 & 3.2534 \\
 & Graph Laplacian & 0.8916 & 0.6668 & 3.0216 \\
 & Spherical spline & 1.2633 & 0.6682 & 2.8379 \\
\bottomrule
\end{tabular}
\end{adjustbox}
\end{table}

The elevated $4\times$ subject-macro NMSE is dominated by a retained extreme PO4 event in one subject--session. Because PO4 is observed at this scale, the fitted ridge prior propagates the event into missing posterior channels; STAR-EEG attenuates the resulting error but does not eliminate it. We retain the affected session in all aggregates rather than excluding it post hoc. A quality-control summary and ratio-of-sums sensitivity analysis are reported in the supplementary material.

\subsection{Within-Partition Reconstruction and Local Baselines}
\begin{figure}[!t]
\centering
\includegraphics[width=0.82\textwidth]{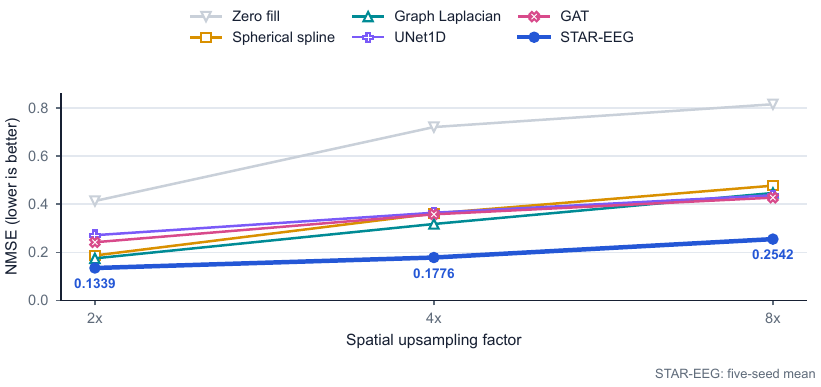}
\caption{Full-montage NMSE on the fixed-mask SEED-IV test partition. STAR-EEG reports five-seed means; UNet1D and GAT report three-seed means; classical methods are deterministic. Representative methods and point estimates are shown for readability; the complete baseline comparison, exact means, and neural seed standard deviations are provided in the supplementary material. Lower is better.}
\Description{A line plot of full-montage normalized reconstruction error against three reconstruction scales. STAR-EEG has lower point estimates than the representative classical and local neural controls in this fixed-partition evaluation. The curves do not describe subject-disjoint evaluation.}
\label{fig:baseline-nmse}
\end{figure}

Across five seeds, STAR-EEG attains full-montage NMSE $0.1339\pm0.0009$, $0.1776\pm0.0011$, and $0.2542\pm0.0034$ at $2\times$, $4\times$, and $8\times$. Figure~\ref{fig:baseline-nmse} compares these means with representative local baselines on the common fixed-mask test partition. In the complete comparison, Graph-Laplacian interpolation is the strongest classical baseline at $2\times$ and $4\times$, while cubic interpolation is marginally lower at $8\times$ (0.4434 versus 0.4461); STAR-EEG reaches 0.2542 at $8\times$. GAT is the strongest displayed learned baseline at $8\times$. The reductions relative to Graph Laplacian are $0.0402$, $0.1395$, and $0.1919$ across the three scales. These within-partition gains are complemented by the subject-disjoint analysis, which demonstrates transfer to participants excluded from model fitting and selection.

\subsection{Spectral and Spatial Fidelity}
Table~\ref{tab:feature-metrics} reports within-partition spectral and spatial summaries. At $2\times$, STAR-EEG and spherical splines have similar bandpower MAE. Spherical splines have lower topomap RMSE, while STAR-EEG has higher bandpower correlation and lower graph-smoothness error, indicating a trade-off between map error and signal-structure retention.

At $4\times$ and $8\times$, STAR-EEG has the lowest bandpower MAE and highest bandpower correlation among the listed methods. At $4\times$, STAR-EEG reduces topomap RMSE from $0.3987$ for Graph Laplacian to $0.1776$ and approaches the spherical-spline result of $0.1678$. At $8\times$, STAR-EEG achieves the lowest topomap RMSE among the listed methods. Its bandpower correlation is $0.9182$, compared with $0.8039$ for spherical splines and $0.7822$ for Graph Laplacian, while its topomap RMSE is $0.3776$, compared with $0.5420$ and $0.6741$. These results support stronger spectral and topographic retention relative to the matched classical controls at higher sparsity.

Subject-disjoint secondary analyses show higher missing-channel topographic correlation for STAR-EEG than for ridge-only and Graph Laplacian in all 15 subjects at both scales. All four unadjusted paired bootstrap intervals exclude zero, and the corresponding Holm-adjusted Wilcoxon $p$ values are 0.000488. Five-band log-power MAE also favors STAR-EEG over ridge-only at both scales and over Graph Laplacian at $4\times$. At $8\times$, STAR-EEG and Graph Laplacian show comparable five-band log-power MAE (mean difference $-0.0427$, 95\% CI $[-0.0941,0.0131]$; Holm $p=0.168823$), while Graph Laplacian has slightly higher spectral-shape correlation. These results identify topographic retention as STAR-EEG's most consistent subject-disjoint feature-level gain, while spectral gains remain scale dependent.

\begin{figure}[!t]
\centering
\includegraphics[width=0.98\textwidth]{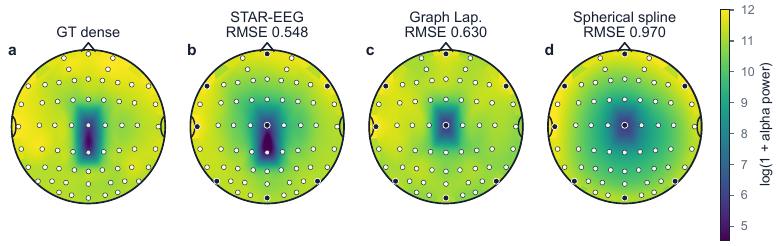}
\caption{Representative alpha-band scalp topology for the fixed held-out window indexed 1280 at $8\times$: (a) dense target, (b) STAR-EEG five-checkpoint ensemble, (c) graph-Laplacian interpolation, and (d) spherical-spline interpolation. Filled dark markers identify the eight observed electrodes in reconstructed panels. All maps share the same $\log(1+\text{alpha power})$ scale; displayed RMSE values are computed against panel (a) for this window only.}
\Description{Four scalp maps compare one dense target with STAR-EEG, graph-Laplacian and spherical-spline estimates in a single alpha-band window. Electrodes are shown on each scalp. The example illustrates spatial pattern retention and is not an aggregate result.}
\label{fig:alpha-topomap}
\end{figure}

Figure~\ref{fig:alpha-topomap} illustrates the $8\times$ reconstruction for one held-out window. The STAR-EEG ensemble has the lowest displayed alpha-map RMSE for this example. The caption specifies its single-window, single-band scope; Table~\ref{tab:feature-metrics} provides the corresponding aggregate evaluation across bands and test windows.

\begin{table}[!t]
\centering
\caption{Within-partition full-montage feature metrics on SEED-IV. Band scores average five bands, with gamma at 30--75 Hz. Topomap RMSE uses test-mean log-bandpower maps; Smooth Err compares window Laplacian energies normalized by channel--time count. STAR-EEG entries average five seeds. Bold marks the best value per scale among the listed methods.}
\label{tab:feature-metrics}
\small
\begin{adjustbox}{max width=\linewidth}
\begin{tabular}{llrrrr}
\toprule
Method & Scale & Band MAE$\downarrow$ & Band Corr$\uparrow$ & Topomap RMSE$\downarrow$ & Smooth Err$\downarrow$ \\
\midrule
Spherical spline & $2\times$ & 0.1982 & 0.9448 & \textbf{0.1277} & 8776.6289 \\
Graph Laplacian & $2\times$ & 0.2380 & 0.9361 & 0.2521 & 8820.1582 \\
STAR-EEG & $2\times$ & \textbf{0.1974} & \textbf{0.9530} & 0.1774 & \textbf{8598.9469} \\
\midrule
Spherical spline & $4\times$ & 0.3252 & 0.9089 & \textbf{0.1678} & 8796.2617 \\
Graph Laplacian & $4\times$ & 0.4266 & 0.8863 & 0.3987 & 9039.3359 \\
STAR-EEG & $4\times$ & \textbf{0.2382} & \textbf{0.9570} & 0.1776 & \textbf{8556.8170} \\
\midrule
Spherical spline & $8\times$ & 0.5992 & 0.8039 & 0.5420 & 9330.5312 \\
Graph Laplacian & $8\times$ & 0.5893 & 0.7822 & 0.6741 & 9441.5410 \\
STAR-EEG & $8\times$ & \textbf{0.4194} & \textbf{0.9182} & \textbf{0.3776} & \textbf{9267.4006} \\
\bottomrule
\end{tabular}
\end{adjustbox}
\end{table}

\subsection{Frozen-Decoder Retention}
Figure~\ref{fig:retention-ablation}(a)--(b) summarizes the ShallowConvNet results; exact values are reported in the supplementary material. The dense test input reaches accuracy $0.5234$ and macro-F1 $0.5221$. STAR-EEG reconstructions achieve accuracies of $0.4626$, $0.4537$, and $0.4202$ from $2\times$ to $8\times$, ranking highest among the compared reconstructed inputs at all three scales. At $8\times$, the $0.4202$ accuracy retains 80.3\% of dense-input performance, leaving a 10.32-percentage-point gap. The complementary EEGNet analysis in the supplement yields the same ranking among reconstructed inputs, although at lower absolute accuracy.

\subsection{Component Ablations}
\begin{figure}[!t]
\centering
\includegraphics[width=0.96\textwidth]{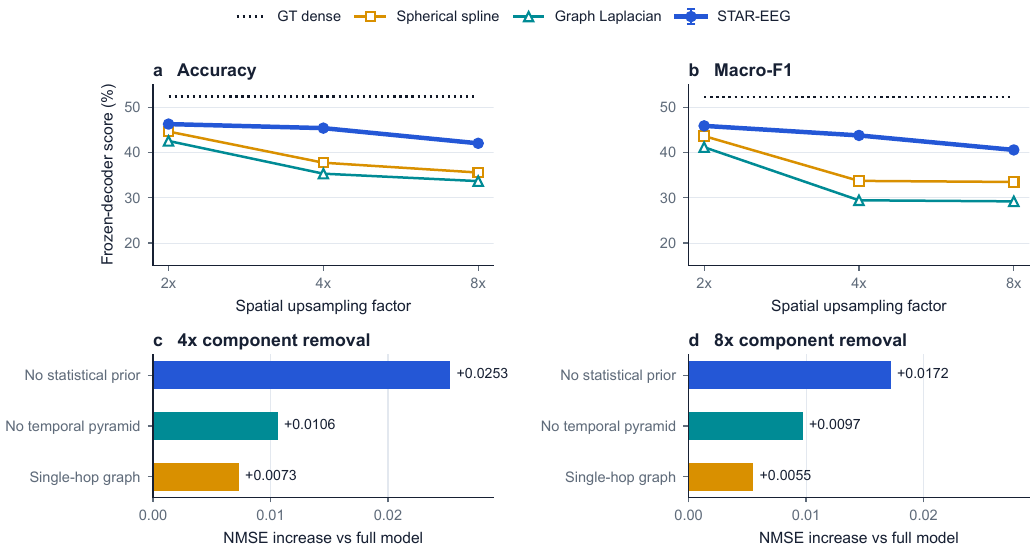}
\caption{Complementary information-retention and component analyses. Panels (a)--(b) show frozen ShallowConvNet accuracy and macro-F1 on dense or reconstructed SEED-IV test signals. STAR-EEG points report mean $\pm$ standard deviation over five reconstruction seeds; deterministic baselines are single evaluations. Panels (c)--(d) show the increase in mean NMSE after removing each component at $4\times$ and $8\times$; larger values indicate greater degradation. The full model aggregates five seeds and each ablation three, so the bars are aggregate-mean differences rather than paired contrasts. Exact values are provided in the supplementary material.}
\Description{Four panels. Two line plots compare frozen ShallowConvNet accuracy and macro-F1 on dense and reconstructed signals. Two horizontal bar charts show changes in mean NMSE after removing the statistical prior, temporal pyramid, or multi-hop propagation. These are fixed-partition aggregate comparisons.}
\label{fig:retention-ablation}
\end{figure}

Component removal consistently degrades reconstruction at both higher-sparsity settings (Fig.~\ref{fig:retention-ablation}(c)--(d)). Across aggregate means, removing the training-only statistical prior produces the largest NMSE increase: $0.0253$ at $4\times$ and $0.0172$ at $8\times$. Removing the temporal pyramid raises NMSE by $0.0106$ and $0.0097$, while restricting propagation to a single hop raises it by $0.0073$ and $0.0055$. This ordering supports the intended division of labor: the statistical prior recovers broad cross-channel structure, while multi-scale graph-temporal processing supplies finer corrections. Full NMSE, PCC, and SNR values are reported in the supplementary material.

These component removals quantify the contribution of each module, whereas the subject-disjoint ridge-only comparison isolates the incremental value of nonlinear refinement over the same fitted coarse prior. Together, the two analyses support combining explicit coarse estimation with learned residual correction.

\subsection{Efficiency}
\label{sec:efficiency}
The scale-specific architectures contain 2.12, 3.92, and 5.05 million parameters at $2\times$, $4\times$, and $8\times$. Batch-one latency on an RTX 4090 is 4.909, 7.379, and 7.812 ms per window (Table~\ref{tab:star-eeg-efficiency}). Batching reduces the reported per-sample time to 0.107--0.400 ms, with peak allocated memory below 408 MB for the tested batch sizes.

The measured batch-one latency of 4.91--7.81 ms for a 4-s input window establishes a hardware-specific reference for low-latency reconstruction. The benchmark isolates model execution; end-to-end deployment latency and direct cross-method speed comparisons additionally require matched preprocessing, hardware, and implementations.

\begin{table}[!t]
\centering
\caption{STAR-EEG forward-pass efficiency on an RTX 4090, measured with random inputs of shape $62\times800$. Timings exclude acquisition and preprocessing.}
\label{tab:star-eeg-efficiency}
\begin{adjustbox}{max width=\linewidth}
\begin{tabular}{lrrrr}
\toprule
Scale & Params & Batch & ms / sample & Peak MB \\
\midrule
$2\times$ & 2.12M & 1 & 4.909 & 20.7 \\
$2\times$ & 2.12M & 48 & 0.107 & 152.5 \\
\addlinespace[2pt]
$4\times$ & 3.92M & 1 & 7.379 & 39.3 \\
$4\times$ & 3.92M & 32 & 0.304 & 407.9 \\
\addlinespace[2pt]
$8\times$ & 5.05M & 1 & 7.812 & 46.9 \\
$8\times$ & 5.05M & 24 & 0.400 & 361.0 \\
\bottomrule
\end{tabular}
\end{adjustbox}
\end{table}

\subsection{Independent-Corpus Evaluation}
Independently trained STAR-EEG models attain full-montage NMSE $0.2209/\allowbreak0.3575/\allowbreak0.4188$ on SEED at $2\times/4\times/8\times$, outperforming spherical-spline and graph-Laplacian interpolation at every scale. This independent-corpus result extends the evidence for the prior--residual design beyond SEED-IV under corpus-specific fitting.

\section{Discussion}
\subsection{Interpreting the Prior--Residual Decomposition}
The clearest evidence for the proposed decomposition comes from the subject-disjoint ridge-only comparison. Holding the coarse map and data protocol fixed isolates the added value of the nonlinear residual, with improvements in all five fold means at both scales. The within-partition ablations provide complementary evidence: removing the statistical prior produces the largest error increase, while removing the temporal pyramid or restricting propagation to one hop also raises error. Together, these observations support assigning broad channel relations to the coarse estimator and structured corrections to the graph-temporal network.

These findings span three scale-specific operating points. The $2\times$ model uses a harmonic prior, whereas the $4\times$ and $8\times$ models use fitted ridge priors with larger graph-temporal architectures. The experiments therefore support the prior--residual design across multiple sparsity regimes, while comparisons across scales reflect the complete configurations rather than observation density alone.

\subsection{Information Retention Across Evaluation Levels}
Waveform error and feature retention reveal different properties of the reconstructed signal. In the within-partition benchmark, spherical splines have lower topomap RMSE at $2\times$ and $4\times$, whereas STAR-EEG improves bandpower correlation. In the subject-disjoint evaluation, STAR-EEG improves topographic correlation over both ridge-only and Graph Laplacian at both scales, even though Graph Laplacian has lower $4\times$ NMSE. The distinction is meaningful: correlation measures similarity of spatial pattern, while squared error remains sensitive to large amplitude deviations.

Frozen-decoder results extend this assessment to information accessible to classifiers trained on dense recordings. Their higher accuracy on STAR-EEG inputs supports improved retention relative to classical interpolation, while the remaining gap to dense inputs shows that reconstruction does not fully replace acquisition.

Together, the waveform, spectral, topographic, and frozen-decoder results support STAR-EEG as a montage-harmonization component for fixed-montage EEG analysis, including affective analysis of responses to multimedia content. Source localization, connectivity recovery, and clinical equivalence remain distinct validation targets.

\subsection{Deterministic Inference and Computational Cost}
STAR-EEG reconstructs each 4-s window in less than 8 ms on the evaluated RTX 4090, providing deterministic and repeatable outputs in a single forward pass. This latency supports low-delay offline and streaming-oriented processing, although end-to-end deployment also depends on acquisition, buffering, preprocessing, and target hardware. Matched implementations are required for direct speed comparisons with diffusion methods.

Deterministic point estimation prioritizes repeatability and computational efficiency. A complementary extension would model the distribution of dense fields compatible with the same sparse observation, enabling uncertainty-aware reconstruction without discarding the explicit prior--residual structure.

\subsection{Generalization and Future Evaluation}
The five subject-disjoint folds cover all 15 SEED-IV participants and consistently exclude test subjects from normalization, prior fitting, neural training, and checkpoint selection. The resulting evidence supports cross-subject transfer for the evaluated fixed masks. Multi-seed fold training and additional cohorts would further separate optimization variability from population variability.

The retained PO4 event further motivates robust or bounded coarse priors for recordings with extreme observed-channel amplitudes.

The subject-disjoint comparisons establish the incremental value of nonlinear refinement over the matched ridge prior and classical interpolation. Future protocol-matched comparisons with learned baselines will position these gains relative to alternative neural reconstruction architectures. The independently fitted SEED experiment further shows that the prior--residual design remains effective on a second corpus under corpus-specific training.

\section{Conclusion}
STAR-EEG formulates sparse-to-dense EEG reconstruction as an explicit decomposition between a scale-specific coarse prior and topology-guided nonlinear refinement, with exact preservation of acquired channels. Matched subject-disjoint comparisons show that residual refinement consistently improves reconstruction relative to the fitted prior, while waveform, spectral, topographic, and frozen-decoder analyses demonstrate substantial retention of signal structure. Together with millisecond-scale deterministic inference, these results support STAR-EEG as a computationally efficient and testable framework for fixed-montage scalp-level reconstruction. The explicit decomposition also provides a clear basis for future extensions to robust priors, variable montages, uncertainty estimation, and broader cohorts.

\section*{Data and Code Availability}
SEED and SEED-IV are third-party datasets available from their original providers under their respective access conditions and are therefore not redistributed here.

\section*{Ethical Compliance}
This secondary analysis of the SEED and SEED-IV datasets was reviewed and approved by the authors' institutional review board and conducted under the providers' access conditions. Original participant recruitment and data-collection procedures are described in the source publications~\cite{zheng2015seed,zheng2018seediv}. No new participants were recruited, and the approved protocol required no additional consent.

\section*{Competing Interests}
The authors declare no competing financial or nonfinancial interests.

\section*{Funding}
This project is partially supported by the National Natural Science Foundation of China (Grant No. 62077039) and the Fundamental Research Funds for the Central Universities, China (Grant No. 20720230106).

\bibliographystyle{ACM-Reference-Format}
\bibliography{references}
\clearpage
\section*{Supplementary Material}
\setcounter{section}{0}
\setcounter{table}{0}
\setcounter{figure}{0}
\setcounter{equation}{0}
\renewcommand{\theHsection}{supp.\arabic{section}}
\renewcommand{\theHtable}{supp.\arabic{table}}
\renewcommand{\theHfigure}{supp.\arabic{figure}}
\renewcommand{\theHequation}{supp.\arabic{equation}}
\renewcommand{\thesection}{S\arabic{section}}
\renewcommand{\thesubsection}{\thesection.\arabic{subsection}}
\renewcommand{\thetable}{S\arabic{table}}
\renewcommand{\thefigure}{S\arabic{figure}}
\renewcommand{\theequation}{S\arabic{equation}}

\section{Evaluation Setting}

The manuscript reports two complementary SEED-IV protocols. The within-partition benchmark uses fixed farthest-point masks and a sample-level split. Its train-fit, train-derived validation, and held-out test partitions contain 28,012, 2,048, and 7,515 four-second windows, respectively. The $2\times$, $4\times$, and $8\times$ settings retain 31, 16, and 8 of the 62 electrodes. STAR-EEG results aggregate seeds 67--71 under the same split and mask at each scale; their standard deviations describe optimization variability within this fixed partition rather than uncertainty across participants.

The subject-disjoint evaluation uses five folds at $4\times$ and $8\times$. Every fold assigns 10 subjects to training, two to validation, and three to testing, covering all 15 held-out subjects once. Fold-specific normalization, ridge maps, neural parameters, and checkpoint selection use only the corresponding training or validation subjects. Each scale--fold run uses optimization seed 67. Trials are segmented into start-aligned, non-overlapping 800-sample windows, with trailing samples discarded.

In both protocols, fitted quantities use training data, checkpoint selection uses the corresponding validation subset, and the held-out test data are reserved for the final metric pass. The independently trained SEED models constitute a separate-corpus reconstruction test rather than zero-shot transfer.

The implementation constructs a six-neighbor electrode graph with row-normalized propagation and self-loops. Its residual blocks mix one-, two-, and three-hop graph operators. The $2\times$ configuration uses hidden width 160 and six graph blocks; the $4\times$ and $8\times$ configurations use widths 192 and 224 with seven and eight blocks. At the two higher sparsity levels, a three-layer temporal pyramid uses dilations $1,2,4,8,16,32$, followed by coarse/fine heads and a gated detail branch.

For $4\times$ and $8\times$, the training-only channel prior uses ridge coefficient $10^{-3}$ times the mean diagonal energy of the observed-channel Gram matrix and fits every fourth time point. The evaluated configurations apply NMSE regularization throughout training, with weights 0.02 and 0.025; correlation, spectral, graph, and bandpower auxiliary weights are zero. At $4\times$, checkpoint selection maximizes
\begin{equation}
 J=\mathrm{PCC}+0.001\,\mathrm{SNR}
 -12\max(0,\mathrm{NMSE}-0.205),
\end{equation}
whereas the $2\times$ and $8\times$ rules minimize validation NMSE. Table~\ref{tab:training} summarizes the remaining scale-specific settings.

\begin{table}[H]
\centering
\caption{Training settings for the within-partition five-seed experiment.}
\label{tab:training}
\begin{tabular}{lrrr}
\toprule
Setting & $2\times$ & $4\times$ & $8\times$\\
\midrule
Sampling rate (Hz) & 200 & 200 & 200\\
Hidden width / graph blocks & 160 / 6 & 192 / 7 & 224 / 8\\
Epoch budget & 50 & 80 & 90\\
Batch size & 48 & 32 & 24\\
Learning rate & $7\times10^{-4}$ & $2.8\times10^{-4}$ & $2.6\times10^{-4}$\\
Weight decay & $10^{-4}$ & $10^{-4}$ & $10^{-4}$\\
Dropout & 0.08 & 0.05 & 0.05\\
NMSE auxiliary weight & 0 & 0.02 & 0.025\\
Temporal pyramid & disabled & 3 layers & 3 layers\\
\bottomrule
\end{tabular}
\end{table}

\section{Strict Subject-Disjoint Evaluation}

\subsection{Primary Missing-Channel Endpoint}

The primary endpoint is per-window missing-channel NMSE, averaged first within each held-out subject and then equally across the 15 subjects. Table~\ref{tab:subject-disjoint-primary} also reports PCC and SNR under the same subject-macro aggregation. Spherical spline is included descriptively; the primary inferential family contains four comparisons: STAR-EEG versus ridge-only and Graph Laplacian at the two scales.

\begin{table}[H]
\centering
\caption{Strict subject-disjoint missing-channel reconstruction. Values are subject-macro mean (sample standard deviation) over 15 held-out subjects.}
\label{tab:subject-disjoint-primary}
\begin{adjustbox}{max width=\linewidth}
\begin{tabular}{llccc}
\toprule
Scale & Method & NMSE & PCC & SNR (dB) \\
\midrule
$4\times$ & STAR-EEG & $3.4325\,(10.4123)$ & $\mathbf{0.7606}$ & $\mathbf{4.8526}$ \\
& Ridge-only & $3.5238\,(10.4316)$ & $0.7102$ & $3.8818$ \\
& Graph Laplacian & $\mathbf{1.4335}\,(3.2347)$ & $0.7170$ & $3.9655$ \\
& Spherical spline & $4.5630\,(11.4402)$ & $0.7248$ & $3.8094$ \\
\midrule
$8\times$ & STAR-EEG & $\mathbf{0.6884}\,(0.7317)$ & $\mathbf{0.7257}$ & $\mathbf{4.2136}$ \\
& Ridge-only & $0.7834\,(0.7517)$ & $0.6680$ & $3.2534$ \\
& Graph Laplacian & $0.8916\,(1.1973)$ & $0.6668$ & $3.0216$ \\
& Spherical spline & $1.2633\,(2.4319)$ & $0.6682$ & $2.8379$ \\
\bottomrule
\end{tabular}
\end{adjustbox}
\end{table}

\subsection{NMSE Sensitivity and Fold-Aware Effects}

Mean-window NMSE weights every window equally within its subject and is sensitive to extreme window ratios. Subject-macro ratio-of-sums (RoS) first sums squared error and target energy within each subject, whereas pooled RoS sums them over all held-out samples. Table~\ref{tab:nmse-sensitivity} shows that Graph Laplacian remains better at $4\times$ under all three estimands. At $8\times$, STAR-EEG is better under the two subject-macro estimands, while pooled RoS slightly favors Graph Laplacian.

\begin{table}[H]
\centering
\caption{Missing-channel NMSE sensitivity analysis under subject-disjoint evaluation. Subject-macro RoS averages subject-level ratios of summed error and target energy; pooled RoS sums energy over all held-out samples.}
\label{tab:nmse-sensitivity}
\begin{adjustbox}{max width=\linewidth}
\begin{tabular}{llrrr}
\toprule
Scale & Method & Mean-window & Subject-macro RoS & Pooled RoS \\
\midrule
$4\times$ & STAR-EEG & 3.4325 & 2.4568 & 0.7173 \\
 & Ridge-only & 3.5238 & 2.5014 & 0.7217 \\
 & Graph Laplacian & \textbf{1.4335} & \textbf{1.2011} & \textbf{0.6798} \\
\midrule
$8\times$ & STAR-EEG & \textbf{0.6884} & \textbf{0.8136} & 0.6821 \\
 & Ridge-only & 0.7834 & 0.8648 & 0.6852 \\
 & Graph Laplacian & 0.8916 & 0.9435 & \textbf{0.6458} \\
\bottomrule
\end{tabular}
\end{adjustbox}
\end{table}

Fold-aware intervals resample the five folds and then the three held-out subjects within each sampled fold. Differences in Table~\ref{tab:fold-aware-effects} are baseline minus STAR-EEG, so positive values favor STAR-EEG. The 95\% intervals describe mean paired effects and are not multiplicity-adjusted; subject-level Wilcoxon $p$ values are Holm-adjusted over the four primary comparisons. At $8\times$, 14 subject differences favor STAR-EEG over Graph Laplacian, while the hierarchical mean-effect interval includes zero. Together, the hierarchical interval, Holm-adjusted Wilcoxon test, and fold- and subject-level directions provide complementary summaries of mean-effect uncertainty and paired consistency.

Paired differences are computed from unrounded subject-level values and may therefore differ slightly from differences between the rounded marginal means in Tables~\ref{tab:subject-disjoint-primary} and~\ref{tab:nmse-sensitivity}.

\begin{table}[H]
\centering
\caption{Fold-aware effects for mean-window missing-channel NMSE (baseline minus STAR-EEG). Positive favors STAR-EEG. CIs resample folds and held-out subjects without multiplicity adjustment; Holm correction applies to the four Wilcoxon tests. Folds and Subjects count favorable mean and subject differences, respectively.}
\label{tab:fold-aware-effects}
\small
\begin{adjustbox}{max width=\linewidth}
\begin{tabular}{llrrrrr}
\toprule
Scale & Comparison & Folds & Mean $\Delta$ (95\% CI) & Rank-biserial & Subjects & Holm $p$ \\
\midrule
$4\times$ & Ridge $-$ STAR & 5/5 & 0.0912 [0.0674, 0.1214] & 1.000 & 15/15 & 0.000244 \\
$4\times$ & Graph $-$ STAR & 3/5 & $-$1.9990 [$-$7.6613, 0.0667] & 0.083 & 10/15 & 0.803955 \\
$8\times$ & Ridge $-$ STAR & 5/5 & 0.0951 [0.0702, 0.1245] & 0.983 & 14/15 & 0.000366 \\
$8\times$ & Graph $-$ STAR & 5/5 & 0.2032 [$-$0.0285, 0.5913] & 0.767 & 14/15 & 0.013428 \\
\bottomrule
\end{tabular}
\end{adjustbox}
\end{table}

\subsection{Secondary Spectral and Topographic Fidelity}

Secondary analyses use missing channels and five bands: delta (1--4 Hz), theta (4--8 Hz), alpha (8--13 Hz), beta (13--30 Hz), and gamma (30--45 Hz). The within-partition analysis uses gamma at 30--75 Hz, so its feature scores and these subject-disjoint scores have different frequency and channel scopes. Log-power MAE and mean window-level topographic correlation are used for paired inference. Percentile intervals use 100,000 paired bootstrap replicates over held-out subjects. These are unadjusted 95\% intervals; Wilcoxon $p$ values use Holm correction over all eight scale-by-metric-by-baseline comparisons. These secondary analyses assess whether waveform-level improvements extend to spectral content and spatial-pattern retention.

\begin{table}[H]
\centering
\caption{Secondary paired spectral and topographic differences (STAR-EEG minus baseline). Negative favors STAR-EEG for log-power MAE; positive favors STAR-EEG for topographic correlation. CIs are unadjusted paired bootstrap intervals; Holm correction applies to the eight Wilcoxon tests. Subjects counts the favorable differences.}
\label{tab:physiology-paired}
\small
\begin{adjustbox}{max width=\linewidth}
\begin{tabular}{lllrrr}
\toprule
Scale & Metric & Baseline & Mean $\Delta$ (95\% CI) & Subjects & Holm $p$ \\
\midrule
$4\times$ & Log-power MAE & Ridge-only & $-0.2075$ [$-0.2383$, $-0.1771$] & 15/15 & 0.000488 \\
$4\times$ & Log-power MAE & Graph & $-0.1108$ [$-0.1336$, $-0.0873$] & 15/15 & 0.000488 \\
$4\times$ & Topographic corr. & Ridge-only & $+0.0607$ [$+0.0487$, $+0.0732$] & 15/15 & 0.000488 \\
$4\times$ & Topographic corr. & Graph & $+0.1107$ [$+0.0917$, $+0.1299$] & 15/15 & 0.000488 \\
$8\times$ & Log-power MAE & Ridge-only & $-0.3605$ [$-0.4983$, $-0.2382$] & 15/15 & 0.000488 \\
$8\times$ & Log-power MAE & Graph & $-0.0427$ [$-0.0941$, $+0.0131$] & 11/15 & 0.168823 \\
$8\times$ & Topographic corr. & Ridge-only & $+0.1758$ [$+0.1485$, $+0.2046$] & 15/15 & 0.000488 \\
$8\times$ & Topographic corr. & Graph & $+0.2419$ [$+0.2163$, $+0.2657$] & 15/15 & 0.000488 \\
\bottomrule
\end{tabular}
\end{adjustbox}
\end{table}

Seven of eight intervals exclude zero, and the corresponding Holm-adjusted $p$ values are 0.000488. The exception is $8\times$ STAR-EEG versus Graph Laplacian log-power MAE. Table~\ref{tab:spectral-topographic} provides the remaining descriptive correlations and shows that Graph Laplacian is slightly higher on $8\times$ spectral-shape correlation.

\begin{table}[H]
\centering
\caption{Secondary subject-disjoint spectral and topographic fidelity on missing channels. Lower is better for log-power MAE; higher is better for correlations.}
\label{tab:spectral-topographic}
\begin{adjustbox}{max width=\linewidth}
\begin{tabular}{llrrrr}
\toprule
Scale & Method & Log-power MAE & Band-power corr. & Shape corr. & Topographic corr. \\
\midrule
$4\times$ & STAR-EEG & \textbf{0.4616} & \textbf{0.8353} & \textbf{0.9796} & \textbf{0.8160} \\
 & Ridge-only & 0.6691 & 0.7871 & 0.9752 & 0.7553 \\
 & Graph Laplacian & 0.5724 & 0.7634 & 0.9783 & 0.7053 \\
\midrule
$8\times$ & STAR-EEG & \textbf{0.6293} & \textbf{0.8327} & 0.9725 & \textbf{0.8115} \\
 & Ridge-only & 0.9898 & 0.6910 & 0.9687 & 0.6357 \\
 & Graph Laplacian & 0.6720 & 0.6643 & \textbf{0.9743} & 0.5696 \\
\bottomrule
\end{tabular}
\end{adjustbox}
\end{table}

\subsection{Diagnostic Analysis of an Extreme Observed-Channel Event}

The largest $4\times$ error is localized to subject 13, session 3 and an extreme PO4 event already present in the raw recording. The recording contains all expected trials, and preprocessing reproduces all 822 evaluated windows exactly; quality-control checks found no nonfinite values, flat windows, or evidence of clipping under the applied heuristic. Because PO4 is observed at $4\times$, the fitted ridge prior propagates the extreme value into missing posterior channels, while residual refinement reduces but does not fully remove the resulting error. The affected session is retained in every aggregate. The ratio-of-sums sensitivity analysis in Table~\ref{tab:nmse-sensitivity} shows that the main conclusions are not determined by a single aggregation rule.

\subsection{Metric and Channel Accounting}

Within-partition signal metrics flatten each dense window over all channels and time before window-wise averaging. Its feature metrics average five per-band scores, compare test-mean log-bandpower maps for topomap RMSE, and normalize graph energy by the channel--time count. The subject-disjoint analysis instead uses missing channels and equal subject weighting, with window-level topographic correlation as specified above.

Full-montage metrics combine observed and missing channels. Under exact observation consistency and nonzero energy denominators,
\begin{equation}
 \mathrm{NMSE}_{\rm full}
 =\mathrm{NMSE}_{\rm miss}\,
 \frac{\|\mathbf X_{\mathcal U}\|_F^2}{\|\mathbf X\|_F^2}.
\end{equation}
The identity holds per window, and the multiplier is its missing-channel signal-energy fraction. Because this fraction varies across windows, a full-montage aggregate cannot be converted to missing-channel NMSE using the electrode count alone.

\subsection{Data Use for Fitting and Selection}

Table~\ref{tab:provenance} specifies the data assigned to each fitting and selection step. The same separation is applied within each subject-disjoint fold, using its training, validation, and test subjects.

\begin{table}[H]
\centering
\caption{Data use for fitting and model selection.}
\label{tab:provenance}
\begin{tabular}{lll}
\toprule
Object & Permitted fitting source & Test use \\
\midrule
Normalization statistics & train-fit only & transform only \\
Ridge channel prior & train-fit only & fixed inference \\
Neural parameters & train-fit only & fixed inference \\
Checkpoint selection & train-derived validation & none \\
Frozen decoder selection & train-derived validation & fixed evaluation \\
Metric aggregation & none & final pass only \\
\bottomrule
\end{tabular}
\end{table}

\section{Complementary Quantitative Results}

\subsection{Frozen EEGNet Evaluation}

The main manuscript reports ShallowConvNet. Table~\ref{tab:downstream-eegnet} provides the complementary EEGNet analysis using the same evaluation logic: the classifier is trained on dense training EEG, selected on training-derived validation data, frozen, and then evaluated on dense or reconstructed test signals. STAR-EEG achieves the highest mean accuracy among the reconstructed inputs at all three scales, with the clearest margins at $4\times$ and $8\times$. This complementary decoder therefore reproduces the ranking observed with ShallowConvNet.

\begin{table}[H]
\centering
\caption{Frozen EEGNet evaluation on SEED-IV. STAR-EEG reports mean $\pm$ standard deviation over five reconstruction seeds.}
\label{tab:downstream-eegnet}
\begin{adjustbox}{max width=\linewidth}
\begin{tabular}{llrr}
\toprule
Input & Scale & Accuracy & Macro-F1 \\
\midrule
GT dense & all & 0.3695 & 0.3290 \\
STAR-EEG & $2\times$ & 0.3462$\pm$0.0017 & 0.3003$\pm$0.0032 \\
Spherical spline & $2\times$ & 0.3453 & 0.2918 \\
Graph Laplacian & $2\times$ & 0.3430 & 0.2947 \\
\midrule
STAR-EEG & $4\times$ & 0.3454$\pm$0.0019 & 0.2860$\pm$0.0016 \\
Spherical spline & $4\times$ & 0.3218 & 0.2524 \\
Graph Laplacian & $4\times$ & 0.3146 & 0.2315 \\
\midrule
STAR-EEG & $8\times$ & 0.3368$\pm$0.0018 & 0.2810$\pm$0.0024 \\
Spherical spline & $8\times$ & 0.3055 & 0.2441 \\
Graph Laplacian & $8\times$ & 0.3102 & 0.2260 \\
\bottomrule
\end{tabular}
\end{adjustbox}
\end{table}

\subsection{Exact Values Underlying the Main-Paper Summary Figure}

Tables~\ref{tab:downstream-shallowconvnet-exact} and~\ref{tab:component-ablation-exact} preserve the exact values behind the compact ShallowConvNet and component-removal panels in Fig.~4 of the main manuscript, including uncertainty terms and the unequal seed scope of the reference and ablation runs.

\begin{table}[H]
\centering
\caption{Exact values underlying Fig.~4(a)--(b). STAR-EEG reports mean $\pm$ standard deviation over five seeds.}
\label{tab:downstream-shallowconvnet-exact}
\small
\begin{adjustbox}{max width=\linewidth}
\begin{tabular}{llrr}
\toprule
Method & Scale & Accuracy$\uparrow$ & Macro-F1$\uparrow$ \\
\midrule
GT dense & $2\times$ & 0.5234 & 0.5221 \\
STAR-EEG & $2\times$ & 0.4626$\pm$0.0036 & 0.4587$\pm$0.0034 \\
Spherical spline & $2\times$ & 0.4462 & 0.4362 \\
Graph Laplacian & $2\times$ & 0.4254 & 0.4116 \\
\midrule
GT dense & $4\times$ & 0.5234 & 0.5221 \\
STAR-EEG & $4\times$ & 0.4537$\pm$0.0033 & 0.4376$\pm$0.0033 \\
Spherical spline & $4\times$ & 0.3774 & 0.3373 \\
Graph Laplacian & $4\times$ & 0.3532 & 0.2945 \\
\midrule
GT dense & $8\times$ & 0.5234 & 0.5221 \\
STAR-EEG & $8\times$ & 0.4202$\pm$0.0043 & 0.4056$\pm$0.0044 \\
Spherical spline & $8\times$ & 0.3557 & 0.3349 \\
Graph Laplacian & $8\times$ & 0.3368 & 0.2921 \\
\bottomrule
\end{tabular}
\end{adjustbox}
\end{table}

\begin{table}[H]
\centering
\caption{Exact values underlying Fig.~4(c)--(d). The reference uses five seeds and each ablation uses three; deltas compare same-scale aggregate means before rounding.}
\label{tab:component-ablation-exact}
\footnotesize
\resizebox{\textwidth}{!}{%
\begin{adjustbox}{max width=\linewidth}
\begin{tabular}{llrrrrrr}
\toprule
Method & Scale & NMSE$\downarrow$ & $\Delta$NMSE & PCC$\uparrow$ & $\Delta$PCC & SNR$\uparrow$ & $\Delta$SNR \\
\midrule
STAR-EEG & $4\times$ & 0.1776$\pm$0.0011 & -- & 0.8909$\pm$0.0004 & -- & 8.64$\pm$0.02 & -- \\
no pyramid & $4\times$ & 0.1882$\pm$0.0010 & +0.0106 & 0.8836$\pm$0.0007 & -0.0074 & 8.30$\pm$0.02 & -0.34 \\
no stat & $4\times$ & 0.2029$\pm$0.0032 & +0.0253 & 0.8742$\pm$0.0021 & -0.0167 & 7.91$\pm$0.08 & -0.73 \\
single hop & $4\times$ & 0.1849$\pm$0.0009 & +0.0073 & 0.8861$\pm$0.0008 & -0.0049 & 8.44$\pm$0.03 & -0.20 \\
\midrule
STAR-EEG & $8\times$ & 0.2542$\pm$0.0034 & -- & 0.8407$\pm$0.0025 & -- & 6.86$\pm$0.07 & -- \\
no pyramid & $8\times$ & 0.2639$\pm$0.0016 & +0.0097 & 0.8339$\pm$0.0011 & -0.0067 & 6.66$\pm$0.03 & -0.20 \\
no stat & $8\times$ & 0.2714$\pm$0.0025 & +0.0172 & 0.8287$\pm$0.0015 & -0.0120 & 6.52$\pm$0.04 & -0.35 \\
single hop & $8\times$ & 0.2597$\pm$0.0013 & +0.0055 & 0.8368$\pm$0.0010 & -0.0038 & 6.76$\pm$0.03 & -0.10 \\
\bottomrule
\end{tabular}
\end{adjustbox}%
}
\end{table}

\subsection{Baseline NMSE and Seed Variability}

Table~\ref{tab:baseline-exact} reports the classical and neural baselines used in the final comparison, together with the means plotted in the main-paper figure.

\begin{table}[H]
\centering
\caption{Within-partition full-montage NMSE. Neural entries are mean $\pm$ sample standard deviation over $n$ seeds; a dash denotes a deterministic method. Lower is better.}
\label{tab:baseline-exact}
\begin{tabular}{lrccc}
\toprule
Method & $n$ & $2\times$ & $4\times$ & $8\times$ \\
\midrule
Zero fill & -- & 0.4128 & 0.7204 & 0.8153 \\
Channel mean & -- & 0.3023 & 0.5261 & 0.6490 \\
Nearest neighbor & -- & 0.2644 & 0.4887 & 0.6822 \\
Linear interpolation & -- & 0.1848 & 0.3526 & 0.4564 \\
Cubic interpolation & -- & 0.1919 & 0.3563 & 0.4434 \\
Spherical spline & -- & 0.1861 & 0.3606 & 0.4766 \\
Graph Laplacian & -- & 0.1741 & 0.3171 & 0.4461 \\
UNet1D & 3 & $0.2705\pm0.0580$ & $0.3639\pm0.0199$ & $0.4367\pm0.0200$ \\
GAT & 3 & $0.2412\pm0.0227$ & $0.3574\pm0.0566$ & $0.4268\pm0.0239$ \\
GraphSAGE & 3 & $0.2923\pm0.0941$ & $0.3703\pm0.0068$ & $0.4976\pm0.0568$ \\
STAR-EEG & 5 & $\mathbf{0.1339}\pm0.0009$ & $\mathbf{0.1776}\pm0.0011$ & $\mathbf{0.2542}\pm0.0034$ \\
\bottomrule
\end{tabular}
\end{table}

\section{Independent-Corpus Evaluation}

Table~\ref{tab:external} reports independently trained SEED models. Each STAR-EEG row aggregates seeds 67--69 after corpus-specific fitting; the training pool contains 27,562 train-fit and 2,048 validation windows, and the test set contains 8,280 windows. This is a separate-corpus reconstruction experiment rather than zero-shot transfer from SEED-IV.

\begin{table}[H]
\centering
\caption{Independent-corpus SEED results. STAR-EEG reports mean $\pm$ standard deviation over three corpus-specific training runs.}
\label{tab:external}
\begin{adjustbox}{max width=\linewidth}
\begin{tabular}{llccc}
\toprule
Dataset & Setting & NMSE$\downarrow$ & PCC$\uparrow$ & SNR$\uparrow$ \\
\midrule
SEED spherical spline & $2\times$ & 0.2667 & 0.8291 & 7.15 \\
SEED graph Laplacian & $2\times$ & 0.2610 & 0.8309 & 6.90 \\
SEED STAR-EEG & $2\times$ & 0.2209$\pm$0.0011 & 0.8533$\pm$0.0007 & 8.29$\pm$0.05 \\
\midrule
SEED spherical spline & $4\times$ & 0.5450 & 0.6781 & 3.24 \\
SEED graph Laplacian & $4\times$ & 0.4583 & 0.6996 & 3.91 \\
SEED STAR-EEG & $4\times$ & 0.3575$\pm$0.0004 & 0.7590$\pm$0.0006 & 5.41$\pm$0.01 \\
\midrule
SEED spherical spline & $8\times$ & 0.7721 & 0.5899 & 1.71 \\
SEED graph Laplacian & $8\times$ & 0.6791 & 0.6008 & 2.10 \\
SEED STAR-EEG & $8\times$ & 0.4188$\pm$0.0028 & 0.7143$\pm$0.0020 & 4.52$\pm$0.04 \\
\midrule
\bottomrule
\end{tabular}
\end{adjustbox}
\end{table}

\end{document}